\pdfoutput=1
\documentclass[11pt]{article}
\usepackage[T1]{fontenc}
\usepackage{microtype,graphicx,booktabs,amsmath}
\usepackage{XCharter}
\usepackage[xcharter,bigdelims,vvarbb]{newtxmath}
\usepackage{hyperref}

\usepackage[letterpaper,left=1in,right=1in,top=1in,bottom=1in,
  headheight=14pt,headsep=16pt,footskip=30pt]{geometry}
\usepackage{xcolor}
\usepackage{natbib}
\setcitestyle{authoryear,round,citesep={;},aysep={,},yysep={;}}
\usepackage{url}
\usepackage{caption}
\usepackage{fancyhdr}
\usepackage{titlesec}
\usepackage[most]{tcolorbox}
\usepackage{wrapfig}

\definecolor{ppteal}{HTML}{1E6F5E}
\definecolor{ppaccent}{HTML}{2A9D8F}
\definecolor{ppabsbg}{HTML}{E6F3EF}
\definecolor{ppink}{HTML}{0F3B30}\definecolor{ppabsbg2}{HTML}{F5FAF8}
\hypersetup{colorlinks=true,linkcolor=ppteal,citecolor=ppaccent!85!black,
  urlcolor=ppaccent!85!black}

\newcommand{\pptitle}{}
\newcommand{\ppauthors}{}
\newcommand{\ppaffils}{}
\newcommand{\pplogos}{}\newcommand{\ppcode}{}\def\ppempty{}
\newcommand{\ppsans}{\fontfamily{phv}\selectfont}
\newcommand{\makepreprinttitle}{\thispagestyle{ppfirst}}
\newcommand{\ppmark}{\begin{tikzpicture}[baseline={(0,-0.36em)},line cap=round,
      >={Stealth[length=4.6pt,width=6.4pt]}]
    \draw[line width=2.2pt,ppaccent,->] (210:0.78em) arc (210:330:0.78em);
    \draw[line width=2.2pt,ppteal,->] (30:0.78em) arc (30:150:0.78em);
    \fill[ppteal] (0,0) circle (0.2em);
  \end{tikzpicture}\hspace{0.45em}{\ppsans\bfseries\color{ppteal}CLS-RSI}}

\definecolor{ppboxbg}{HTML}{EEF5F3}
\newtcolorbox{pptitlebox}{enhanced,breakable=false,frame hidden,boxrule=0pt,
  arc=6pt,colback=ppboxbg,left=16pt,right=16pt,top=14pt,bottom=12pt,
  before skip=0pt,after skip=16pt}
\RenewDocumentEnvironment{abstract}{+b}
  {\begin{pptitlebox}\raggedright
   {\fontsize{12}{14}\selectfont\ppmark\par}\vspace{9pt}
   {\ppsans\bfseries\fontsize{19}{23}\selectfont\pptitle\par}\vspace{10pt}
   {\ppsans\bfseries\small\ppauthors\par}\vspace{3pt}
   {\ppsans\footnotesize\ppaffils\par}\vspace{10pt}
   {\justifying\small\setlength\parskip{4pt}#1\par}\vspace{8pt}
   {\ppsans\footnotesize\begin{minipage}[c]{0.55\linewidth}\raggedright\textbf{Date:} \today
    \ifx\ppcode\ppempty\else\\[1pt]\textbf{Code:} \href{\ppcode}{\ppcode}\fi
    \end{minipage}%
    \ifx\pplogos\ppempty\else\hfill\begin{minipage}[c]{0.43\linewidth}\raggedleft\pplogos\end{minipage}\fi\par}\end{pptitlebox}}
  {}
\providecommand{\justifying}{\leftskip=0pt\rightskip=0pt\parfillskip=0pt plus 1fil\relax}

\renewcommand{\headrulewidth}{0.4pt}
\renewcommand{\headrule}{{\color{ppaccent}\hrule width\headwidth height\headrulewidth}\vskip-\headrulewidth}
\fancypagestyle{ppfirst}{\fancyhf{}\fancyfoot[C]{\small\thepage}\renewcommand{\headrulewidth}{0pt}}
\fancypagestyle{plain}{\fancyhf{}\fancyfoot[C]{\small\thepage}\renewcommand{\headrulewidth}{0pt}}

\titleformat{\section}{\Large\bfseries\color{ppteal}}{\thesection.}{0.5em}{}
\titleformat{name=\section,numberless}{\Large\bfseries\color{ppteal}}{}{0pt}{}
\titleformat{\subsection}{\large\bfseries\color{ppteal}}{\thesubsection.}{0.5em}{}
\titleformat{\subsubsection}{\normalsize\bfseries\itshape\color{ppteal}}{\thesubsubsection.}{0.5em}{}
\titleformat{\paragraph}[runin]{\normalsize\bfseries\color{ppteal}}{}{0pt}{}
\titlespacing*{\section}{0pt}{14pt plus 4pt minus 2pt}{6pt plus 1pt}
\titlespacing*{\subsection}{0pt}{10pt plus 3pt minus 2pt}{4pt plus 1pt}
\titlespacing*{\subsubsection}{0pt}{8pt plus 2pt minus 1pt}{3pt}
\titlespacing*{\paragraph}{0pt}{0pt}{0.6em}
\usepackage{needspace}
\usepackage{etoolbox}
\pretocmd{\section}{\Needspace{7\baselineskip}}{}{}
\pretocmd{\subsection}{\Needspace{5\baselineskip}}{}{}

\DeclareCaptionLabelSeparator{pppipe}{\ $\vert$\ }
\usepackage{algorithm,algorithmic}
\usepackage{xcolor}
\usepackage{colortbl}
\usepackage{capt-of}
\usepackage{tikz}
\usetikzlibrary{arrows.meta,calc}
\definecolor{bestc}{HTML}{9FD8CB}
\definecolor{secondc}{HTML}{DAF0EA}
\definecolor{oursc}{HTML}{EEF7F5}
\definecolor{tk}{HTML}{CBE8E0}
\definecolor{tw}{HTML}{E2E2E2}
\definecolor{tf}{HTML}{2A9D8F}
\definecolor{tb}{HTML}{E76F51}
\definecolor{headc}{HTML}{E4F1ED}
\definecolor{zebrac}{HTML}{F5FAF8}
\definecolor{groupc}{HTML}{EAF4F1}
\definecolor{groupt}{HTML}{1E6F5E}
\newcommand{\tier}[1]{{\color{tf}\scriptsize$\blacksquare$}\,\textbf{#1}}
\newcommand{\headrow}{\rowcolor{headc}}
\newcommand{\grouprow}[2]{\rowcolor{groupc}\multicolumn{#1}{@{}l}{\color{groupt}\textit{#2}}}
\newcommand{\cls}{CLS-RSI}
\newcommand{\sq}{SearchQA}
\newcommand{\hp}{HotpotQA}

\makeatletter
\newif\ifpf@wrap
\def\pf@tabsep{9pt}
\newsavebox\pf@tabbox
\newlength\widetab
\newcommand{\colgraphic}[2]{\ifpf@wrap\includegraphics[width=\linewidth]{#2}\else\includegraphics[width=#1\linewidth]{#2}\fi}
\usepackage{placeins}
\def\pf@place{!tbp}
\g@addto@macro\appendix{\def\pf@place{!htbp}}
\renewcommand{\topfraction}{0.6}
\renewcommand{\textfraction}{0.2}\renewcommand{\floatpagefraction}{0.95}
\newenvironment{coltab}
  {\begin{lrbox}{\pf@tabbox}\setlength\tabcolsep{\pf@tabsep}\tabular}
  {\endtabular\end{lrbox}\ifdim\wd\pf@tabbox>\linewidth\resizebox{\linewidth}{!}{\usebox\pf@tabbox}\else\usebox\pf@tabbox\fi}
\def\pf@next{}
\newcommand{\pfplace}[1]{\gdef\pf@next{#1}}\def\pf@begin#1{\ifx\pf@next\@empty\edef\pf@do{\noexpand\begin{#1}[\pf@place]}\else\edef\pf@do{\noexpand\begin{#1}[\pf@next]}\gdef\pf@next{}\fi\pf@do}
\NewDocumentEnvironment{panefloat}{m O{tbp}}{\pf@begin{#1}}{\end{#1}}
\NewDocumentEnvironment{wfloat}{m O{tbp} m}
  {\pf@wraptrue\def\pf@tabsep{4pt}\begin{wrap#1}{r}{#3\textwidth}\centering}
  {\end{wrap#1}\aftergroup\WF@startfloating}\newcommand{\wrapclear}{\par\ifnum\c@WF@wrappedlines>\@ne
  \vspace{\dimexpr\baselineskip*(\c@WF@wrappedlines-1)\relax}\global\c@WF@wrappedlines\@ne\fi}
\makeatother

\renewcommand{\pptitle}{CLS-RSI: Complementary Learning Systems\\for Recursive Self-Improving Agents}
\renewcommand{\ppauthors}{Ziyang Zhou\textsuperscript{1,*},
  Fangzhou Xie\textsuperscript{2,*},
  Ziqi Liu\textsuperscript{3},
  Moayad Aloqaily\textsuperscript{4},
  Kun Wang\textsuperscript{1,\dag},
  Yang Liu\textsuperscript{1}}
\renewcommand{\ppaffils}{\textsuperscript{1}Nanyang Technological University,
  \textsuperscript{2}Huazhong University of Science and Technology,\\
  \textsuperscript{3}Carnegie Mellon University,
  \textsuperscript{4}United Arab Emirates University\\[2pt]
  \textsuperscript{*}Equal contribution\quad
  \textsuperscript{\dag}Corresponding author}
\renewcommand{\pplogos}{\includegraphics[height=0.4in]{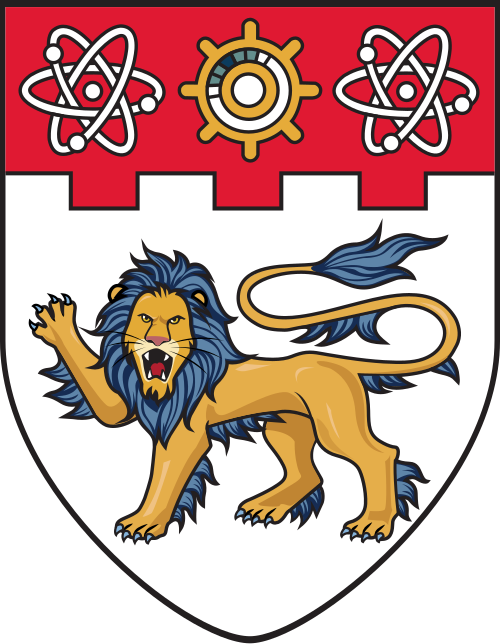}\hspace{8pt}\includegraphics[height=0.4in]{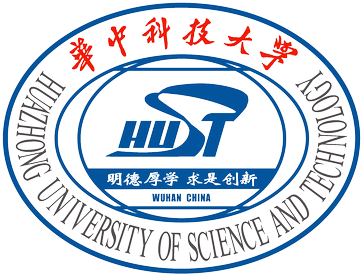}\hspace{8pt}\includegraphics[height=0.4in]{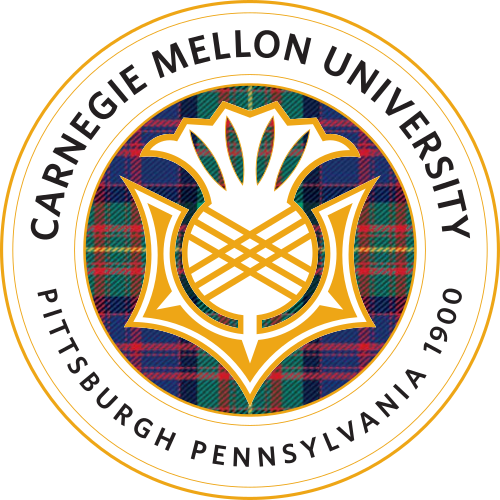}\hspace{8pt}\includegraphics[height=0.4in]{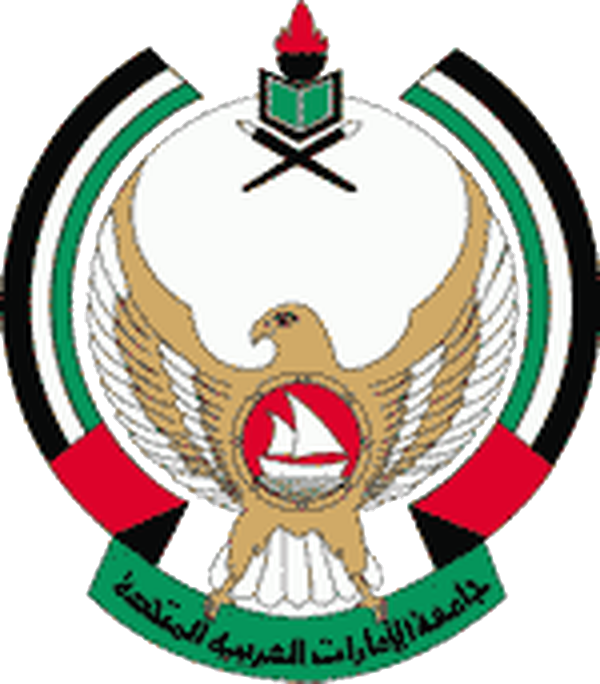}}
\renewcommand{\ppcode}{https://github.com/Azhou0/CLS-RSI}
\begin{document}
\makepreprinttitle
\suppressfloats
\begin{abstract}
Recursive self-improving (RSI) agents learn from their own experience by updating either their model weights or, with the model frozen, the prompts, skills and code of their harness. Most harness-level methods keep an edit whenever it raises the benchmark mean, yet an edit learned from a few failures acts on every later input, so it can break answers the agent already got right and fail to transfer to unseen tasks. We introduce \cls{}, which follows complementary learning systems (CLS) theory and separates two update speeds: a fast wake stage admits scoped skills and code only if they fix more than they break on paired probes of recent failures and solved tasks, and a slow sleep stage moves a skill into the always-on core only if held-out tasks lose no more than re-evaluation noise. Judged by the criteria of model editing, the fast stage checks efficacy and locality, measured by negative flips from correct to incorrect, while only the slow stage can test generality. Across nine QA, coding and deep-search benchmarks, \cls{} outperforms twelve self-improvement methods, including GEPA, ACE, ADAS and MetaHarness, with the best score on six and an average of 77.11 against 68.35 for the strongest. It passes 83.33\% of Terminal-Bench 2.0 tasks against 76.67\%, leads on DeepSearchQA by 16 points, and is the only method above its initial harness on every transfer benchmark.
\end{abstract}

\section{Introduction}
Recursive self-improvement (RSI) lets an agent improve itself from its own
experience, either by training its model weights on self-generated data
\citep{zelikman2022star,yuan2024selfrewarding,su2026coevorsi} or, with the
model frozen, by using task feedback to rewrite the instructions, skills and
code it runs with, which we call its harness
\citep{jin2026flashrsi,recursiveharness2026,lee2026metaharness}. We study the
second setting. Tasks
keep arriving, and even one benchmark mixes failures that call for different,
sometimes conflicting fixes. Therefore, an agent that keeps improving itself faces two demands that a single round of optimization does not. It must learn from each new batch of failures while keeping the answers it already gets right and extending its gains to related, unseen tasks.

Improving a benchmark mean is not the same as improving the agent. A mean records only how many more tasks an edit fixes than it breaks. As a result, it can rise while correct answers turn wrong (Figure~\ref{fig:teaser}, top). As a task
stream shifts, the edits of current RSI methods interfere with unseen tasks and
erode acquired capabilities
\citep{chen2026continual,yu2026forget,zhao2026codingforget}, and their gains
often fail to reach held-out tasks \citep{ding2026hda}. Of twelve
optimizers \citep{jin2026flashrsi}, 10 fall below their initial harness on
DeepSearchQA and 7 on SWE-bench Verified.

Consider an edit that asks the agent to copy a name verbatim from supporting
text. It removes ambiguity when a question calls for a formal name, but turns a
correct answer into an exact-match error when the reference expects a common
name. Such localized regressions appear in released harnesses. We compare twelve released harnesses per source with their own starting harnesses on matched questions (Appendix~\ref{sec:development}, Table~\ref{tab:slices}). SearchQA evolution increases exact match (EM) by 2.6 points on a HotpotQA development slice, while its yes/no subset decreases by 3.1. On a shifted split, the overall score barely changes ($-0.4$), while yes/no questions lose 9.1 points. When later edits break answers that earlier
edits made correct, the result is forgetting.

\begin{wfloat}{figure}[t]{0.5}
\centering
\colgraphic{0.8}{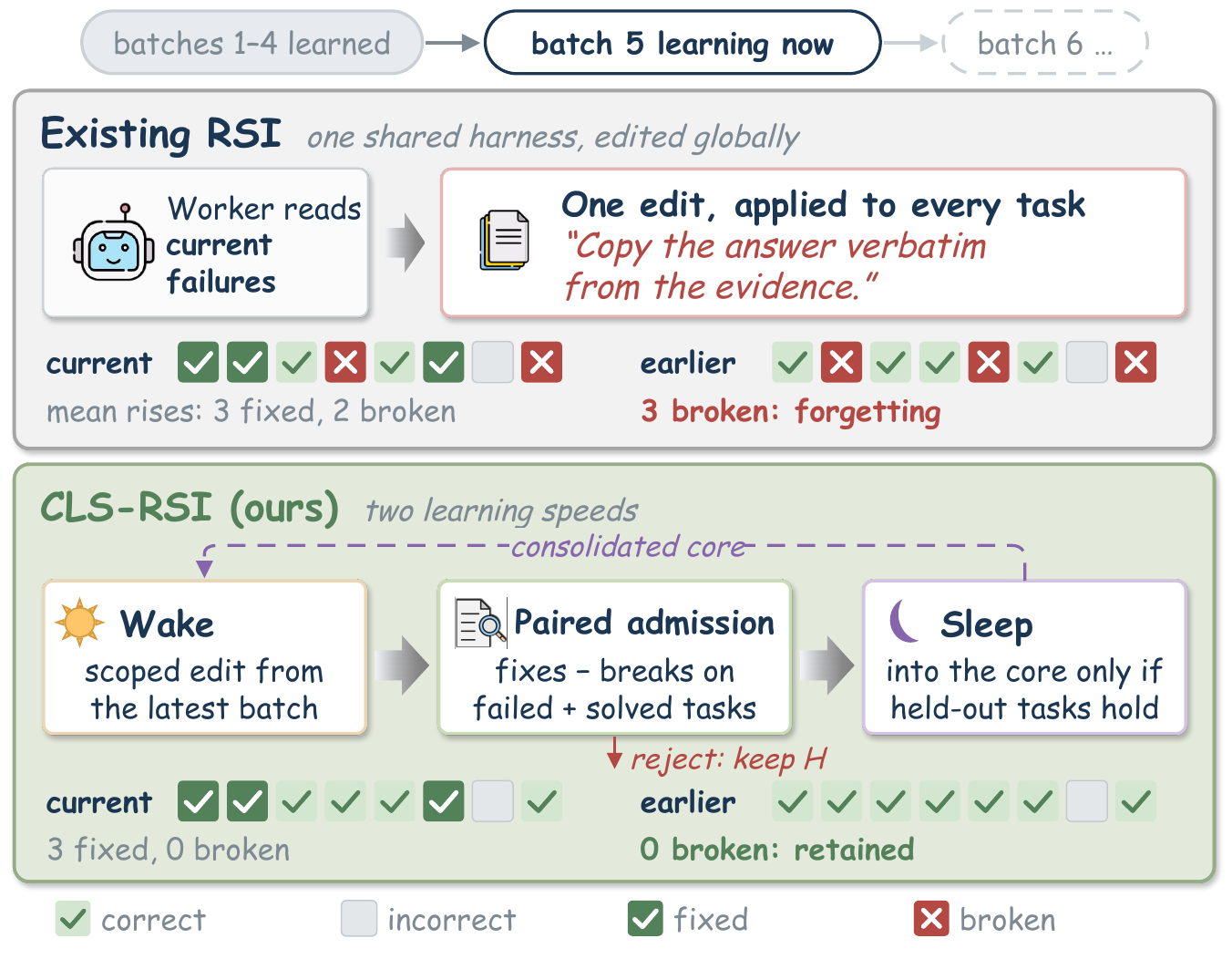}
\caption{Negative flips in continual RSI. Top: an existing method applies a worker edit to all tasks; the mean on the current batch rises while correct
answers on the current and earlier batches turn wrong. Bottom: \cls{} writes
scoped wake-stage edits, admits each by paired flips on failed and solved
tasks, and the sleep stage promotes an edit to the always-on core only when
held-out tasks lose no more than noise. }
\label{fig:teaser}
\end{wfloat}

We therefore treat each self-modification as an edit and judge it by the
criteria of model editing \citep{meng2022rome,meng2023memit,yao2023editing}:
\emph{efficacy} on the failures that motivated it, \emph{locality} on tasks it
should not affect, measured by \emph{negative flips} from correct to incorrect
\citep{yan2021pct,srivastava2020compat}, and \emph{generality} to unseen tasks.
The motivating batch can check efficacy and locality but not generality. A rule
written into the always-on core acts on inputs its motivating failures never
covered (Eq.~\eqref{eq:domain}). Moreover, a fast test on the latest batch is biased upward: because its probes are selected by the incumbent's outcomes, re-evaluation noise alone makes an edit with no effect look helpful
(Eq.~\eqref{eq:conditioned}). Generality instead requires a slower test on tasks chosen without regard to those outcomes. Therefore, the criteria call for two update speeds.

Complementary learning systems (CLS) theory holds that the hippocampus learns
quickly from single episodes, while the neocortex integrates them slowly through
replay during sleep \citep{mcclelland1995,kumaran2016}.
\cls{} transfers this division to RSI (Figure~\ref{fig:teaser}, bottom).
Fast wake-stage updates write scoped skills and code from the latest failures and
are admitted by a paired comparison on current failures and successes. Slow
sleep-stage updates replay recent experience, drop skills that do not replicate
and narrow skills implicated in regressions. As in generalization-optimized
consolidation \citep{sun2023organizing}, a skill enters the always-on core only
when held-out tasks show no loss beyond noise, and otherwise remains scoped.

\begin{figure*}[t]
\centering
\includegraphics[width=\textwidth]{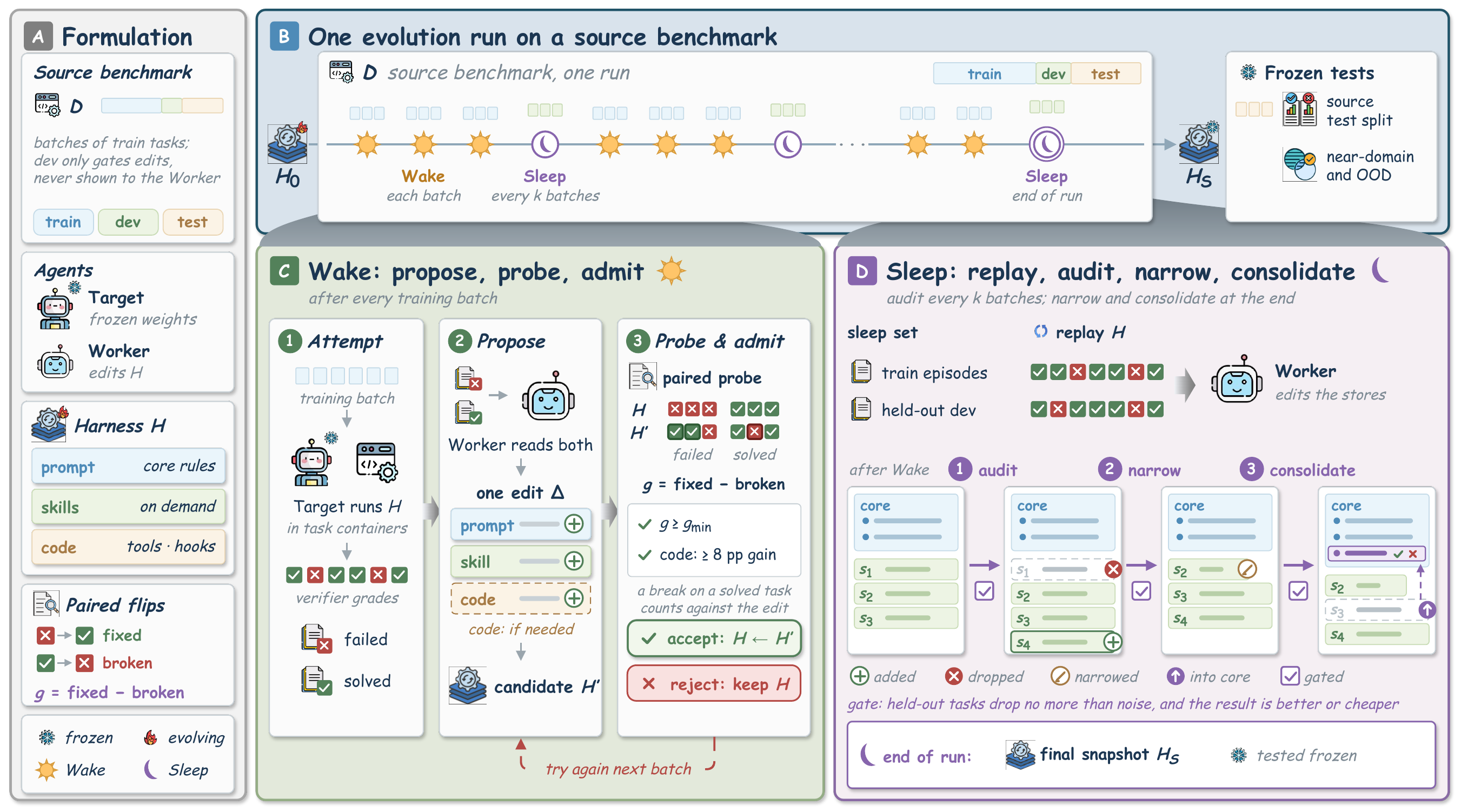}
\caption{Overview of \cls{}. (A) A frozen target model runs a harness $H$
(prompt, on-demand skills and code) that a worker edits; development tasks
only gate edits, by paired flips. (B) On a source benchmark, the wake stage runs
after every training batch and the sleep stage every $k$ batches and at the end;
the final snapshot is tested frozen. (C) The wake stage admits an edit only if
its fixes minus breaks on failed and solved tasks reach $g_{\min}$. (D) The sleep
stage replays training episodes and held-out tasks, drops skills that are not
missed, narrows skills that break tasks and moves supported skills into the core,
keeping a step only if held-out tasks lose no more than noise.}
\label{fig:method}
\end{figure*}

We make three contributions. First, we show that a rising mean can hide
localized regressions of up to 9.1 points, and formulate RSI as a sequence of
edits judged by efficacy, locality and generality through paired flips
(Section~\ref{sec:method}). Second, we introduce \cls{}
(Figure~\ref{fig:method}) and give its gates a statistical reading. Paired probes reduce the variance of admission, but probes chosen by the incumbent's outcomes favor edits with no effect. As a result, each admitted edit is re-tested on held-out tasks with a margin set by re-evaluation noise. Third, across nine QA, coding and deep-search benchmarks, \cls{} outperforms twelve published self-improvement methods, including GEPA, ACE, ADAS and MetaHarness. It achieves the best score on six, passes 83.33\% of Terminal-Bench 2.0 tasks against 76.67\%, increases the nine-benchmark average to 77.11 against 68.35 and is the only method above the initial harness on each near-domain and out-of-domain benchmark.

\section{Related Work}
\suppressfloats[t]
\paragraph{Recursive Self-Improvement.}
Automated agent improvement has moved from optimizing prompts and pipelines
\citep{yang2024opro,guo2024evoprompt,khattab2024dspy,yuksekgonul2024textgrad,agrawal2025gepa}
and searching over workflows and whole agents
\citep{hu2025adas,zhang2025aflow,zhang2025dgm} to RSI, in which an agent with a
frozen model rewrites its own harness
\citep{lee2026metaharness,recursiveharness2026,jin2026flashrsi,zhang2026selfharness,du2026livingharness}.
Recent methods constrain the edit space \citep{modularrsi2026}, regularize
proposal and selection \citep{rrsi2026}, restrict edits to task-agnostic
components \citep{zhang2026harnesscompass}, accept a skill edit only if a
held-out score improves \citep{skillopt2026} or keep variants that improve
without regressions \citep{zhang2026darwinx}. Others compile task runs into
skill files \citep{evoharness2026}, learn from trajectory evidence
\citep{lin2026ahe}, write a harness per task \citep{zhang2026jitagent} or adapt
model checkpoints as the harness evolves \citep{su2026coevorsi}. Audits find
that much of the gain comes from overfitting and additional test-time compute
\citep{ding2026hda}, that frequent updates may not help held-out performance
\citep{zheng2026seagym}, and that capabilities erode under continued
self-evolution \citep{chen2026continual,yu2026forget,zhao2026codingforget}.
Harness continual learning \citep{kang2026hcl} commits a candidate only if it
also keeps an anchor set solved. Most of these methods select candidates by aggregate score. By Eq.~\eqref{eq:acc-flips}, such a score can hide the tasks an edit breaks, whereas \cls{} admits each edit by its paired fixes and breaks on individual
tasks.

\paragraph{Continual Learning.}
Sequential training can overwrite earlier knowledge \citep{mccloskey1989},
trading stability against plasticity \citep{mermillod2013}. Regularization
\citep{kirkpatrick2017}, gradient constraints \citep{lopezpaz2017} and replay
\citep{rolnick2019,scialom2022continual} reduce forgetting in weights, and
model editing \citep{meng2022rome,meng2023memit,yao2023editing} and
regression-free updates \citep{yan2021pct,srivastava2020compat} ask that a change
leave unrelated inputs intact. However, a harness edit has no gradient to regularize. Agent memories accumulate experience without weight updates, as
verbal lessons \citep{shinn2023reflexion}, distilled insights
\citep{zhao2024expel}, playbooks \citep{zhang2025ace}, skill libraries
\citep{wang2023voyager}, graph, latent or reasoning memories
\citep{zhang2025gmemory,zhang2026memgen,reasoningbank2026}, cross-domain experience bases \citep{tang2025agentkb}, or routed memory
systems \citep{routedcl2026}, yet simple in-context learning can match them
\citep{clbench2026,continualskillbench2026}. These memories judge a lesson by the task that produced it, not by the tasks it may break; \cls{} tests
each edit on tasks the harness already solves.

\paragraph{Complementary Learning Systems.}
In CLS theory, the hippocampus stores episodes quickly and the neocortex
extracts their shared structure slowly through replay
\citep{mcclelland1995,kumaran2016}, and a prior schema speeds consolidation
\citep{tse2007schemas}. \citet{sun2023organizing} show that unregulated
consolidation can overfit noise and propose consolidating a memory only when it
aids generalization. CLS-inspired learners realize both speeds in network
weights \citep{kemker2018fearnet,pham2021dualnet,arani2022clser}. Recent agent methods realize the slow loop in the policy
\citep{opdevolver2026,muhtar2026complementaryrl}. \cls{} realizes both in a
harness: scoped skills form the fast store, the always-on core the slow one, and
its sleep gate (Eq.~\eqref{eq:sleep-gate}) turns regulated consolidation into a
noise-tolerant test on held-out tasks.

\section{Methodology}
\label{sec:method}
\cls{} treats RSI as a stream of harness edits and checks each edit for the
stability that continual learning requires. Section~\ref{sec:setting} defines
the setting and the flip-based criteria, Section~\ref{sec:wake} the fast wake
stage, and Section~\ref{sec:sleep} the slow sleep stage and its consolidation
gate (Figure~\ref{fig:method}).

\subsection{Problem Setting}
\label{sec:setting}
A source benchmark provides training, development and test splits
$D^{\mathrm{tr}}$, $D^{\mathrm{dev}}$ and $D^{\mathrm{te}}$. A harness snapshot
$H$ holds the instructions, on-demand skills and code of a frozen target model,
whose score $s(H,x)\in\{0,1\}$ on task $x$ is random because the target samples.
RSI processes $D^{\mathrm{tr}}$ as a stream of batches
$B_1,\ldots,B_S$. After each batch, a worker model reads scored training attempts and proposes an edit, which yields a candidate $H'$. The worker never sees development
tasks, which only gate edits. The final snapshot $H_S$ is
evaluated frozen on $D^{\mathrm{te}}$ and on near-domain and out-of-domain
benchmarks that take no part in evolution (Figure~\ref{fig:method}). Because
each score is binary, comparing two snapshots on the same tasks reduces to
counting the tasks that one snapshot solves and the other fails.

\paragraph{Flips.}
For a candidate $H'$, an incumbent $H$ and a task set $S$, the positive and
negative flips are
\begin{align}
F^{+}_{S}(H',H) &= \{x\in S : s(H,x)=0,\ s(H',x)=1\},\nonumber\\
F^{-}_{S}(H',H) &= \{x\in S : s(H,x)=1,\ s(H',x)=0\},
\label{eq:flips}
\end{align}
and the accuracy change depends only on their difference,
\begin{equation}
\mathrm{Acc}_S(H')-\mathrm{Acc}_S(H)=\frac{|F^{+}_{S}|-|F^{-}_{S}|}{|S|},
\label{eq:acc-flips}
\end{equation}
so a rising mean can hide many negative flips. As in regression-free model
updates \citep{yan2021pct,srivastava2020compat}, we report the negative flip
rate $\mathrm{NFR}_S(H',H)=|F^{-}_{S}(H',H)|/|S|$ and call positive and negative
flips fixes and regressions.

\paragraph{Efficacy, Locality and Generality.}
Following model editing \citep{meng2022rome,meng2023memit,yao2023editing}, an
edit motivated by failures $B$ has efficacy $|F^{+}_{B}|/|B|$, locality
$1-\mathrm{NFR}_{S_{\mathrm{out}}}$ on tasks it should not change (tasks the incumbent already solves), and
generality
$\mathrm{Acc}_{S_{\mathrm{new}}}(H')-\mathrm{Acc}_{S_{\mathrm{new}}}(H)$ on tasks
used neither to propose nor to admit it: held-out tasks of the source benchmark
and, once evolution ends, other benchmarks. The wake stage measures the first two
on its probes, the sleep stage the third on held-out tasks.

\paragraph{Objective.}
RSI seeks a final snapshot that is accurate on unseen tasks,
\begin{equation}
\max_{H_S}\ \mathrm{Acc}_{D^{\mathrm{te}}}(H_S),
\label{eq:objective}
\end{equation}
while each step keeps what already works: an admitted edit must fix more of the
tasks it is judged on than it breaks, and its losses on held-out tasks must stay
within those of re-running an unchanged harness. The objective rewards
plasticity and the step condition enforces stability
\citep{mccloskey1989,mermillod2013}. Following
complementary learning systems \citep{mcclelland1995,kumaran2016}, a fast wake
stage learns from the latest batch and a slow sleep stage reorganizes what the
wake stage learned (Algorithm~\ref{alg:cls} in Appendix~\ref{sec:impl-details}).

\subsection{Wake Stage: Fast Edits with Paired Admission}
\label{sec:wake}
The target attempts a training batch with the incumbent, and the worker reads
failed and solved examples and proposes skills, prompt rules or, for mechanical
failures such as turn exhaustion, bounded edits to tools and middleware hooks.
A skill carries an applicability condition and is loaded only when the target
judges it to hold. The candidate runs on a probe set $P=B^{-}\cup B^{+}$
of current failures and sampled current successes, and is compared with the incumbent's stored scores on them. A text edit
is credited only with flips on tasks where an edited skill was loaded; for code, each probe counts. With $\tilde F^{\pm}$ the credited flips, the candidate is admitted if
\begin{equation}
g(H',H)=|\tilde F^{+}_{P}|-|\tilde F^{-}_{P}|\ \ge\ g_{\min},
\label{eq:wake}
\end{equation}
with $g_{\min}=1$. Because $B^{+}$ contains tasks the incumbent solves, each regression an edit causes on them counts against it. Code must also raise the
probe success rate by at least 8 percentage points over the text-only
candidate, or the incumbent for code-only edits, because a code edit acts on all tasks rather than only where a skill loads.

\paragraph{Noise in Paired Comparisons.}
Two standard facts set how far a net gain can be trusted. First, pairing
removes task difficulty, as in McNemar's test \citep{mcnemar1947}. Let $H'$
behave like $H$, and let two evaluations of task $x$ disagree with probability
$\rho_x$, in either direction with equal chance. On $n$ tasks chosen without
regard to the incumbent's scores, the paired net gain
$g_S=\sum_{x\in S}[s(H',x)-s(H,x)]$ then has mean $0$ and variance
$\sum_x\rho_x=\rho n$, where $\rho$ is the mean disagreement rate; tasks need
not be alike. Comparing independent samples of size $n$ adds task difficulty
and has variance $2np(1-p)$ for a mean pass rate $p$. With $\rho=0.09$,
measured by re-running an unchanged harness in a calibration run, and $p=0.8$,
the paired standard deviation is $\sqrt{0.09/0.32}\approx0.53$ times the
unpaired one.

Second, wake probes are selected by the incumbent's outcomes and compared with
its stored scores, so they regress to the mean \citep{barnett2005rtm}. With a
common disagreement rate, a stored failure becomes a success on re-evaluation
with probability $(\rho/2)/(1-p)$ and a stored success becomes a failure with
probability $(\rho/2)/p$, so an edit with no effect has
\begin{equation}
\mathbb{E}[g_P]=\frac{\rho}{2}\Big(\frac{|B^{-}|}{1-p}-\frac{|B^{+}|}{p}\Big),
\label{eq:conditioned}
\end{equation}
about $0.94\rho|P|$ with $p=0.8$ and as many failures as successes. Crediting
only probes on which an edited skill was loaded reduces this term but does not
remove it. The wake stage is therefore a permissive filter, and the sleep stage
re-tests each admitted edit on tasks chosen without regard to the incumbent's
outcomes, where $g_S$ has variance $\rho n$.

\subsection{Sleep Stage: Replication and Gated Consolidation}
\label{sec:sleep}
\paragraph{Replication.}
Under the periodic schedule, a short sleep stage runs every $k=3$ wake batches,
and a full sleep stage runs at the end of the run. For up to four skills $p$ admitted in
the window, the sleep stage re-runs without $p$ up to eight recent attempts $R_p$ that
loaded $p$. It drops $p$ unless removal costs at least one task net,
$|F^{-}_{R_p}(H\setminus p,H)|-|F^{+}_{R_p}(H\setminus p,H)|\ge1$, or the
worker keeps or merges it.

\paragraph{Noise-Tolerant Gate.}
The worker then sees the whole window, merges and prunes skills, distills
procedural skills from contrasting failures and successes, and may add one piece
of code at the dominant failure location. The proposal is scored on
development and window tasks. With $g_c$ its net gain on the $n_c$ scored
tasks from source benchmark $c$, $g=\sum_c g_c$ and $\kappa$ the tokens per
task, it is kept if
\begin{align}
&g_c\ \ge\ -m(n_c)\ \ \forall c, \qquad m(n)=\big\lceil z\sqrt{\rho\,n}\,\big\rceil,\nonumber\\
&g\ \ge\ g_{s}\ \ \text{or}\ \ \big(g\ge0\ \text{and}\ \kappa(H')\le\kappa(H)\big),
\label{eq:sleep-gate}
\end{align}
where $z=1$ and $g_s=1$ if it adds a skill or
code ($0$ otherwise); code must add at least one task net beyond the text edits.
Because $\sqrt{\rho n_c}$ is the standard deviation of $g_c$ for an unchanged harness, the margin $m(n_c)$ tolerates only re-run disagreement. The first line keeps a gain on one benchmark from hiding a loss
beyond noise on another; with a single source it is implied by the second line.

\begin{figure*}[t]
\centering
\includegraphics[width=\textwidth]{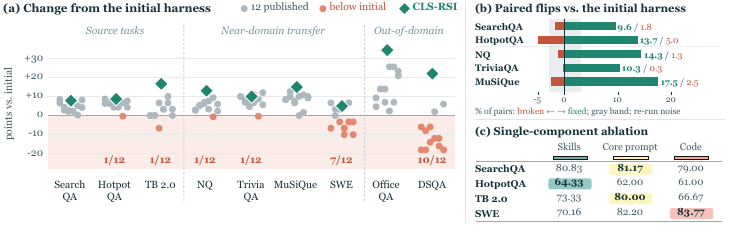}
\caption{Gains without breaking. (a) Score of each harness minus the initial
harness on the nine benchmarks. Red dots fall below the initial harness, and red
counts give how many of the twelve published optimizers do so. (b) Paired flips of
the \cls{} harnesses against the initial harness on the same questions, as a
share of evaluated answers, for the source and near-domain QA benchmarks; the
gray band is the flip rate between two evaluations of one unchanged harness. (c)
Single-component ablations in which only skills, only the core prompt or only
harness code may change during evolution; bold values mark the best setting for
each benchmark.}
\label{fig:breaking}
\end{figure*}

\paragraph{Repeated Gates.}
Each periodic sleep stage requires a nonnegative
net gain across development and window tasks.
Since the evaluation window changes across stages,
the noise margin applies to each comparison
individually. A multiplicity correction would raise $z$ and widen the margin, so $z=1$ is the
stricter setting. End to end, the final harnesses break 0.3--5.0\% of QA answers
relative to the initial harness, and below 3\% on four of five benchmarks
(Figure~\ref{fig:breaking}b).

\paragraph{Gated Consolidation.}
At the end of the run, the sleep stage replays development tasks and training
episodes. An audit drops skills that are not missed,
narrowing tightens skills implicated in regressions, and consolidation may
rewrite as always-on core rules the skills that helped at least as often as
they harmed and were loaded on at least three solved tasks. The new core must
pass the first line of Eq.~\eqref{eq:sleep-gate} and, in place of the second,
have $g\ge0$ or no higher token cost. The sleep stage then emits $H_S$.

The gate is needed because consolidation enlarges an edit's domain. With
$\Omega_p$ the inputs that load skill $p$, $\pi=\Pr(x\in\Omega_p)$ and
$\Delta(x)$ the change in expected score when $p$ becomes a core rule,
\begin{equation}
\mathbb{E}_x\Delta(x)=\pi\,\mathbb{E}[\Delta\mid x\in\Omega_p]+(1-\pi)\,\mathbb{E}[\Delta\mid x\notin\Omega_p].
\label{eq:domain}
\end{equation}
Because the wake stage credits flips only inside $\Omega_p$, only held-out tasks from the
source benchmark can estimate the second term. In the terms of \citet{sun2023organizing},
scoped skills play the fast hippocampal notebook and the core the slow
neocortical student, and a skill that fails the gate remains scoped, like a
hippocampus-dependent memory.

\section{Experiments}
\label{sec:experiments}

\begin{table*}[t]
\centering\scriptsize\setlength{\tabcolsep}{1.5pt}\colorlet{avgc}{gray!9}
\caption{Main results on nine benchmarks (0--100; exact match for QA,
pass rate for coding, official score otherwise). The initial harness and twelve
optimizers use the
\href{https://ruc-nlpir.github.io/FlashRSI/project-assets/results-matrix.html?v=7}{published
final scores} \citep{jin2026flashrsi}, and \cls{} uses the same target and worker
models. Transfer columns evaluate a frozen source harness without further
evolution, and the gray Avg.\ columns average each tier and all
nine benchmarks. Dark and light cells mark the best and second-best
score in each column, including ties and excluding the initial harness; the
shaded row is \cls{}.}
\label{tab:miniagent-overview}
\begin{tabular*}{\textwidth}{@{\extracolsep{\fill}}lrrr>{\columncolor{avgc}}r@{\hspace{6pt}}rrrr>{\columncolor{avgc}}r@{\hspace{6pt}}rr>{\columncolor{avgc}}r@{\hspace{6pt}}>{\columncolor{avgc}}r@{}}
\toprule
 & \multicolumn{4}{c}{Source task} & \multicolumn{5}{c}{Near-domain transfer}
 & \multicolumn{3}{c}{Out-of-domain transfer} & \multicolumn{1}{c}{All} \\
\cmidrule(lr){2-5}\cmidrule(lr){6-10}\cmidrule(lr){11-13}\cmidrule(l){14-14}
Method & SearchQA & HotpotQA & Terminal & Avg. & NQ & TriviaQA & MuSiQue & SWE & Avg. & OfficeQA & DSQA & Avg. & Avg. \\
\midrule
Initial harness & 76.43 & 59.00 & 66.67 & 67.37 & 59.33 & 74.33 & 65.83 & 80.00 & 69.87 & 27.91 & 52.00 & 39.96 & 62.39 \\
SkillOpt & 82.93 & 65.33 & 66.67 & 71.64 & 62.00 & 84.33 & 74.17 & \cellcolor{bestc}\textbf{86.67} & \cellcolor{secondc}76.79 & 37.21 & 46.00 & 41.61 & 67.26 \\
OPRO & 80.71 & 65.33 & 66.67 & 70.90 & 64.67 & 81.33 & \cellcolor{secondc}78.33 & 80.00 & 76.08 & 41.86 & 44.00 & 42.93 & 66.99 \\
AHE & 78.57 & 64.33 & 60.00 & 67.63 & 66.33 & 79.00 & 73.33 & 83.33 & 75.50 & 34.88 & 46.00 & 40.44 & 65.09 \\
ACE & \cellcolor{secondc}84.71 & 66.33 & 70.00 & 73.68 & 62.67 & \cellcolor{secondc}85.33 & 75.83 & 70.00 & 73.46 & 30.23 & 54.00 & 42.12 & 66.57 \\
EvoPrompt & 76.71 & 58.67 & \cellcolor{secondc}76.67 & 70.68 & 58.67 & 74.00 & 67.50 & \cellcolor{bestc}\textbf{86.67} & 71.71 & 34.88 & 40.00 & 37.44 & 63.75 \\
GEPA & 84.64 & \cellcolor{secondc}66.67 & 70.00 & \cellcolor{secondc}73.77 & 61.67 & \cellcolor{bestc}\textbf{86.33} & 75.83 & 70.00 & 73.46 & 51.16 & 34.00 & 42.58 & 66.70 \\
ADAS & \cellcolor{bestc}\textbf{84.86} & \cellcolor{bestc}\textbf{67.67} & 66.67 & 73.07 & 62.33 & 84.33 & 74.17 & 73.33 & 73.54 & 32.56 & 34.00 & 33.28 & 64.44 \\
DarwinX & 79.29 & 66.00 & 66.67 & 70.65 & 64.67 & 83.00 & 75.83 & 83.33 & 76.71 & 41.86 & 34.00 & 37.93 & 66.07 \\
MetaHarness & 79.14 & 63.33 & 73.33 & 71.93 & 65.67 & 81.00 & 72.50 & 76.67 & 73.96 & 41.86 & 38.00 & 39.93 & 65.72 \\
ModularRSI & 78.64 & 63.33 & 70.00 & 70.66 & 67.00 & 81.00 & 65.83 & 73.33 & 71.79 & \cellcolor{secondc}53.49 & 40.00 & 46.75 & 65.85 \\
RRSI & 81.64 & 65.67 & 73.33 & 73.55 & \cellcolor{secondc}68.67 & 83.00 & 76.67 & 76.67 & 76.25 & \cellcolor{secondc}53.49 & 36.00 & 44.75 & \cellcolor{secondc}68.35 \\
Evo-Harness & 80.64 & 63.33 & 66.67 & 70.21 & 65.33 & 80.00 & 75.00 & 76.67 & 74.25 & 48.84 & \cellcolor{secondc}58.00 & \cellcolor{secondc}53.42 & 68.28 \\
\midrule \rowcolor{oursc} \cls{} & 84.21 & \cellcolor{bestc}\textbf{67.67} & \cellcolor{bestc}\textbf{83.33} & \cellcolor{bestc}\textbf{78.40} & \cellcolor{bestc}\textbf{72.33} & 84.33 & \cellcolor{bestc}\textbf{80.83} & \cellcolor{secondc}85.00 & \cellcolor{bestc}\textbf{80.62} & \cellcolor{bestc}\textbf{62.26} & \cellcolor{bestc}\textbf{74.00} & \cellcolor{bestc}\textbf{68.13} & \cellcolor{bestc}\textbf{77.11} \\
\bottomrule
\end{tabular*}

\end{table*}

\subsection{Experimental Setup}
\label{sec:exp-setup}

\paragraph{Harness and Models.}
We follow the protocol of \citet{jin2026flashrsi} and evolve its reference
harness, a compact tool-calling loop with three editable parts,
a core system prompt, skills loaded on demand, and tool and middleware code.
Production coding agents such as Claude Code have the same parts at a larger
scale; the reference harness keeps them small enough to inspect each accepted
edit. As in that protocol, a frozen DeepSeek V4.1 Flash target answers tasks and a DeepSeek
V4 Pro worker proposes edits.

\paragraph{Benchmarks.}
We use nine QA, coding and deep-search benchmarks, organized in three tiers
(Table~\ref{tab:miniagent-overview}).
\tier{Source tasks}, on which the harness evolves: \sq{}
\citep{dunn2017searchqa}, \hp{} \citep{yang2018hotpotqa} and Terminal-Bench 2.0
\citep{terminalbench2026}.
\tier{Near-domain transfer}: Natural Questions \citep{kwiatkowski2019natural}
from a harness evolved on \sq{}, TriviaQA \citep{joshi2017triviaqa} from \sq{},
MuSiQue \citep{trivedi2022musique} from \hp{}, and SWE-bench Verified
\citep{jimenez2024swebench} from Terminal-Bench. \tier{Out-of-domain transfer}:
OfficeQA Pro \citep{officeqa2026} from \sq{} and DeepSearchQA from \hp{}.
Transfer benchmarks are used only for testing, with the source harness frozen.

\paragraph{Baselines.}
We compare with the initial harness and twelve self-improvement methods: the
prompt optimizers OPRO \citep{yang2024opro}, EvoPrompt \citep{guo2024evoprompt}
and GEPA \citep{agrawal2025gepa}, the agent design search ADAS
\citep{hu2025adas}, the context engineering method ACE \citep{zhang2025ace},
SkillOpt \citep{skillopt2026} and Evo-Harness \citep{evoharness2026} for
skills, and the harness optimizers AHE \citep{lin2026ahe}, DarwinX
\citep{zhang2026darwinx}, MetaHarness \citep{lee2026metaharness}, ModularRSI
\citep{modularrsi2026} and RRSI \citep{rrsi2026}, using their published final
scores and frozen source harnesses \citep{jin2026flashrsi}.

\paragraph{Implementation Details.}
\cls{} uses one configuration everywhere, $g_{\min}=1$ and $k=3$;
Appendix~\ref{sec:impl-details} gives the full procedure
(Algorithm~\ref{alg:cls}), the other hyperparameters (Table~\ref{tab:hparams})
and the batch sizes and metrics (Table~\ref{tab:impl}).

\subsection{Main Results}
\label{sec:main-results}
\paragraph{Overall Performance.}
\cls{} outperforms all twelve methods on average and achieves the best score
on six of nine benchmarks (Table~\ref{tab:miniagent-overview}). Averaged over
the nine benchmarks, it scores 77.11, against 68.35 for the strongest baseline
(RRSI), 66.70 for GEPA, 66.57 for ACE and 62.39 for the initial harness. On
source tasks, \cls{} matches the best method (ADAS) on \hp{} and leads
EvoPrompt on Terminal-Bench by 6.66 points. On near-domain transfer it
leads on Natural Questions (+3.66) and MuSiQue (+2.50), and the largest margins
appear out of domain: +8.77 on OfficeQA Pro and +16.00 on DeepSearchQA. On the
remaining three benchmarks it trails the best optimizer by 0.65 points on \sq{},
2.00 on TriviaQA and 1.67 on SWE-bench Verified. No published method is
consistently strong: eight different methods hold the best baseline score on at
least one benchmark, whereas \cls{} is first or second on seven of nine.
By tier, \cls{} averages 78.40 on source tasks, 80.62 on near-domain transfer
and 68.13 out of domain, ahead of the best baselines, GEPA (73.77), SkillOpt
(76.79) and Evo-Harness (53.42), by 4.63, 3.83 and 14.71.

\paragraph{Transfer to Unseen Benchmarks.}
The gains transfer to unseen benchmarks without hurting them. Edits chosen on
a source task can hurt the tasks they are transferred to. Among the published optimizers, strength on source tasks does not predict transfer: GEPA
has the highest source average of the twelve but ranks fifth out of domain,
whereas Evo-Harness, first out of domain, ranks eleventh on source tasks.
Figure~\ref{fig:breaking}a compares each method with its own starting point.
On DeepSearchQA, 10 of the 12 published optimizers fall below the initial
harness, by up to 18 points; on SWE-bench Verified, 7 of 12 do. \cls{} is the
only method above the initial harness on all nine benchmarks. Out of domain, it
scores 62.26 on OfficeQA Pro against 53.49 for RRSI and 74.00 on DeepSearchQA
against 58.00 for Evo-Harness.

\paragraph{Paired Flips.}
\label{sec:retention}
The gains come from fixes, not from trading broken answers for new ones. Because a mean can rise while correct answers break, Figure~\ref{fig:breaking}b pairs each question with the initial harness. On the two source and three near-domain QA
benchmarks, the \cls{} harnesses fix 9.6--17.5\% of questions and
break 0.3--5.0\%. Because two evaluations of one unchanged harness already disagree on about 3\% of questions in each direction, the broken share remains near this
re-evaluation floor everywhere except \hp{} (5.0\%), while fixes exceed it
several times over. On TriviaQA, for example, the \sq{} harness fixes 31
questions and breaks 1, and on \sq{} itself it fixes 134 of 1,400
and breaks 25.

\subsection{Ablation Study}
\label{sec:ablations}
\begin{wfloat}{table}[t]{0.5}
\centering\footnotesize\setlength{\tabcolsep}{0.8pt}
\caption{Ablation on the fast wake stage and the slow sleep stage. Wake only edits after each batch without any sleep stage, and sleep only runs the sleep
stage without wake-stage edits. Wake + end-of-run sleep adds one sleep stage
after the last batch, and wake + periodic sleep, the full \cls{}, also runs it
every $k=3$ batches. SWE evaluates the frozen Terminal-Bench harness. Dark and
light shading mark the best and second-best setting.}
\label{tab:timing-combined}
\begin{coltab}{@{\extracolsep{\fill}}lrrrr@{}}
\toprule
 & \multicolumn{2}{c}{QA EM (\%)} & \multicolumn{2}{c}{Coding pass (\%)} \\
\cmidrule(lr){2-3}\cmidrule(l){4-5}
Setting & \sq{} & \hp{} & TB 2.0 & SWE \\
\midrule
Wake only & 80.43 & 58.67 & 73.33 & \cellcolor{secondc}84.00 \\
Sleep only & 83.71 & 55.33 & 63.33 & 81.50 \\
Wake + end-of-run sleep & \cellcolor{bestc}\textbf{84.93} & \cellcolor{secondc}60.33 & \cellcolor{secondc}76.67 & 83.00 \\
\rowcolor{oursc} Wake + periodic sleep & \cellcolor{secondc}84.21 & \cellcolor{bestc}\textbf{67.67} & \cellcolor{bestc}\textbf{83.33} & \cellcolor{bestc}\textbf{85.00} \\
\bottomrule
\end{coltab}

\end{wfloat}
\paragraph{Ablation on Wake and Sleep Stages.}
\label{sec:timing}
To isolate the contribution of each stage, we run the wake stage alone, the
sleep stage alone, and the wake stage with a sleep stage either once at the end
of the run or periodically (Table~\ref{tab:timing-combined}). Combining the
wake stage with a periodic sleep stage yields the best coding results: 83.33\% on
Terminal-Bench against 73.33\% for the wake stage alone, and 85.00\% on frozen
SWE-bench against 84.00\%. As the sleep stage alone is the weakest coding schedule (63.33\% and 81.50\%), neither speed suffices
by itself. Relative to a single sleep stage at the end of the run, periodic sleep increases frozen SWE-bench from 83.00\% to 85.00\%. On \hp{}, periodic sleep reaches 67.67 EM, against 58.67 for the wake stage alone and 60.33 with one sleep stage at the end. \sq{} is the exception, where a single
consolidation at the end of the run yields the highest score (84.93 against 84.21).

\pfplace{!b}\begin{panefloat}{table}[!ht]
\centering\small\setlength{\tabcolsep}{4pt}
\caption{Worker-model comparison with the same DeepSeek V4.1 Flash target
model. Terminal-Bench pass pools two runs per worker. Tokens average all phases of a run,
including testing, and time is an upper bound on the wall-clock time of each run.}
\label{tab:worker-cost}
\begin{coltab}{@{\extracolsep{\fill}}lrrrr@{}}\toprule
& Terminal-Bench& \multicolumn{2}{c}{Tokens (M)} & Time \\
\cmidrule(lr){3-4}
Worker & pass (\%) & In & Out & (h) \\
\midrule
DeepSeek V4 Pro & \cellcolor{bestc}\textbf{83.33} & 527.39 & 11.32 & $\leq$15.2 \\
GLM 5.3 & \cellcolor{secondc}76.67 & 289.52 & 6.61 & $\leq$12.4 \\
Kimi K3.1 Pro & 73.33 & 389.13 & 8.36 & $\leq$14.9 \\
GPT 5.6 Sol & \cellcolor{bestc}\textbf{83.33} & 390.55 & 8.14 & $\leq$14.4 \\
\bottomrule\end{coltab}
\end{panefloat}

\paragraph{Ablation on Editable Components.}
We let the wake stage edit one component and hold the other two fixed (Figure~\ref{fig:breaking}c). On QA, text
edits outperform code edits: skills and the core prompt reach 80.83 and 81.17
EM on \sq{} against 79.00 for code, and 64.33 and 62.00 on \hp{} against 61.00.
On coding, the core prompt and code matter more: core-prompt-only evolution
passes 80.00\% of Terminal-Bench tasks, and code-only evolution solves 83.77\%
of frozen SWE-bench tasks against 70.16\% for skills alone. As no component wins everywhere, \cls{} lets the wake stage edit all three.

\subsection{Sensitivity Analysis}
\label{sec:sensitivity}
\begin{wfloat}{figure}[t]{0.56}
\centering
\colgraphic{0.5}{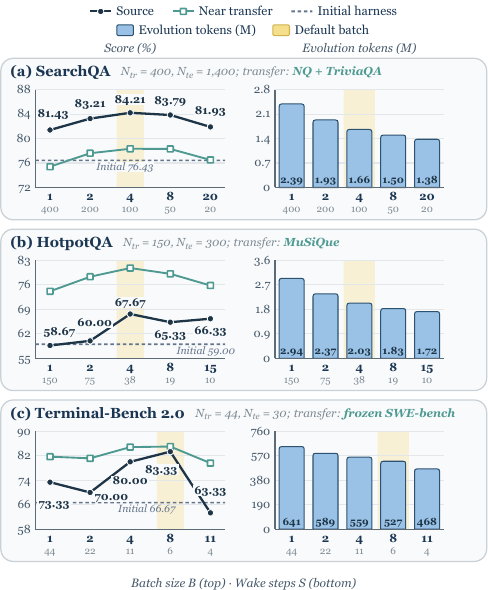}
\caption{Effect of the wake-stage batch size $B$ across three training scales under the
standard splits: (a) \sq{} ($N_{\mathrm{tr}}=400$, $N_{\mathrm{te}}=1{,}400$),
(b) \hp{} ($N_{\mathrm{tr}}=150$, $N_{\mathrm{te}}=300$), and (c)
Terminal-Bench 2.0 ($N_{\mathrm{tr}}=44$, $N_{\mathrm{te}}=30$). Left: source
score, frozen near-domain transfer, and the fixed initial-harness baseline; each point is a single run.
Right: evolution token cost per run. Shaded bands mark the default batch size ($B=4$ for QA,
$B=8$ for Terminal-Bench); the second x-axis row shows the resulting number of
wake steps per run, $S=\lceil N_{\mathrm{tr}}/B\rceil$.}
\label{fig:batch-ablation}
\end{wfloat}

\paragraph{Sensitivity to Batch Size.}
\label{sec:batch-ablation}
Because the wake stage proposes one edit per batch, the batch size $B$ sets how
many wake steps a run takes. Because training pools range from 44 tasks on
Terminal-Bench to 400 on \sq{}, we sweep matched relative batch sizes
(Figure~\ref{fig:batch-ablation}). Accuracy peaks at intermediate batches while
evolution cost falls monotonically toward a fixed floor. With $B=1$ the worker
sees isolated failures and writes instance-specific edits, which lowers \hp{} to 58.67, below the initial harness. The coarsest batches leave only 4--20 wake
steps and lower both source and transfer accuracy, dropping Terminal-Bench to
63.33\%, below the initial harness. The defaults ($B=4$ for QA and $B=8$ for
Terminal-Bench) yield the best source accuracy and near-domain transfer on all
three benchmarks.

\paragraph{Sensitivity to the Worker Model.}
\label{sec:worker}
We replace the DeepSeek V4 Pro worker with the target fixed (Table~\ref{tab:worker-cost}). All four workers keep
Terminal-Bench above the initial harness (66.67\%): GPT 5.6
Sol matches DeepSeek V4 Pro at 83.33\%, GLM 5.3 reaches 76.67\%,
and Kimi K3.1 Pro reaches 73.33\%. The gains thus hold
across workers, and a stronger worker yields larger gains.

\paragraph{Sensitivity to the Harness.}
\label{sec:claude-code}
We also evolve Claude Code with the same models (Table~\ref{tab:claude-code}).
In our configuration, the wake stage can add only skills and
the sleep stage can change only the always-on rules file. On \sq{}, \cls{} gains
13.65 points, more than any published optimizer gains over its own initial
harness, and transfers to Natural Questions (+11.61), TriviaQA (+17.00) and
OfficeQA Pro (+13.21), with at least eight fixes per break on the three QA
benchmarks. On Terminal-Bench it gains 6.67 points, and its frozen harness gains
6.67 on SWE-bench Verified without breaking a solved task.
\begin{panefloat}{table}[t]
\centering
\small\newsavebox{\ccbox}\newlength{\ccw}\settowidth{\ccw}{00.00\hspace{0.35em}{\scriptsize\bfseries +00.00}}\def\ccbegin{\begin{lrbox}{\ccbox}\begin{tabular}{l*{6}{>{\hspace{3pt}}l}}}\def\ccend{\end{tabular}\end{lrbox}\resizebox{\textwidth}{!}{\usebox{\ccbox}}}\setlength{\tabcolsep}{9pt}
\def\ccc{}\renewcommand{\cellcolor}[1]{\def\ccc{#1}}\renewcommand{\grouprow}[2]{\rowcolor{groupc}\multicolumn{#1}{l}{\color{groupt}\textit{#2}}}\newcommand{\cclsrow}{\rowcolor{oursc}}\newcommand{\ccshade}[1]{\ifx\ccc\empty#1\else{\setlength{\fboxsep}{0pt}\colorbox{\ccc}{#1}}\fi}\newcommand{\ccx}[2]{\hspace{-3pt}\ccshade{\rule[-0.3\baselineskip]{0pt}{\baselineskip}\hspace{3pt}\makebox[\ccw][l]{#1\hspace{0.35em}{\scriptsize#2}}\hspace{3pt}}}\newcommand{\cch}[2]{\multicolumn{1}{c}{\begin{tabular}[b]{@{}c@{}}#2\end{tabular}}}\newcommand{\dpos}[1]{{\color{tf!70!black}+#1}}
\newcommand{\dneg}[1]{{\color{tb}$-$#1}}
\newcommand{\dzer}{{\color{gray}0.00}}
\caption{Claude Code as the evolved harness, with the same target and worker
models and columns grouped as in Table~\ref{tab:miniagent-overview}. Each cell shows the score and, beside it, the change from its block's initial harness.
Published rows are the Claude Code results of \citet{jin2026flashrsi}, and best of twelve takes each
column's maximum. Because local rows are rerun on our evaluation sets, only changes compare across blocks. Dark and light cells mark the largest and second-largest
change, including ties; the last row lists the paired fixes and breaks (\%) of
\cls{} against the local initial harness.}
\label{tab:claude-code}
\ccbegin
\toprule
& \multicolumn{2}{c}{Source task} & \multicolumn{3}{c}{Near-domain}
& \multicolumn{1}{c}{Far OOD} \\
\cmidrule(lr){2-3}\cmidrule(lr){4-6}\cmidrule(l){7-7}
Method & \cch{\sq{}}{\sq{}} & \cch{TB 2.0}{Terminal-\\Bench 2.0} & \cch{NQ}{Natural\\Questions}& \cch{TQA}{TriviaQA} & \cch{SWE}{SWE-bench\\Verified} & \cch{Office}{OfficeQA\\Pro} \\
\midrule
\grouprow{7}{Published} \\
Initial harness & 73.93 & 63.33 & 56.67 & 68.67 & 76.67 & 44.19 \\
SkillOpt & \ccx{83.14}{\dpos{9.21}} & \cellcolor{secondc}\ccx{70.00}{\dpos{6.67}} & \cellcolor{secondc}\ccx{69.00}{\dpos{12.33}} & \ccx{82.00}{\dpos{13.33}} & \cellcolor{secondc}\ccx{80.00}{\dpos{3.33}} & \ccx{46.51}{\dpos{2.33}} \\
ACE & \ccx{83.93}{\dpos{10.00}} & \ccx{66.67}{\dpos{3.33}} & \ccx{64.00}{\dpos{7.33}} & \cellcolor{secondc}\ccx{85.67}{\dpos{17.00}} & \ccx{73.33}{\dneg{3.33}} & \ccx{41.86}{\dneg{2.33}} \\
GEPA & \ccx{82.43}{\dpos{8.50}} & \ccx{66.67}{\dpos{3.33}} & \ccx{65.33}{\dpos{8.67}} & \ccx{83.67}{\dpos{15.00}} & \ccx{76.67}{\dzer} & \ccx{41.86}{\dneg{2.33}} \\
MetaHarness & \cellcolor{secondc}\ccx{85.07}{\dpos{11.14}} & \cellcolor{secondc}\ccx{70.00}{\dpos{6.67}} & \ccx{64.00}{\dpos{7.33}} & \cellcolor{bestc}\ccx{86.33}{\bfseries\dpos{17.67}} & \cellcolor{secondc}\ccx{80.00}{\dpos{3.33}} & \cellcolor{secondc}\ccx{53.49}{\dpos{9.30}} \\
RRSI & \ccx{82.79}{\dpos{8.86}} & \cellcolor{bestc}\ccx{76.67}{\bfseries\dpos{13.33}} & \ccx{64.00}{\dpos{7.33}} & \ccx{83.67}{\dpos{15.00}} & \cellcolor{secondc}\ccx{80.00}{\dpos{3.33}} & \cellcolor{secondc}\ccx{53.49}{\dpos{9.30}} \\
Best of twelve & \cellcolor{secondc}\ccx{85.07}{\dpos{11.14}} & \cellcolor{bestc}\ccx{76.67}{\bfseries\dpos{13.33}} & \cellcolor{bestc}\ccx{69.67}{\bfseries\dpos{13.00}} & \cellcolor{bestc}\ccx{86.33}{\bfseries\dpos{17.67}} & \cellcolor{bestc}\ccx{83.33}{\bfseries\dpos{6.67}} & \cellcolor{secondc}\ccx{53.49}{\dpos{9.30}} \\
\midrule
\grouprow{7}{Local runs} \\
Initial harness & 68.40 & 70.00 & 43.83 & 61.33 & 73.33 & 45.28 \\
\cclsrow\cellcolor{oursc}\cls{} & \cellcolor{bestc}\ccx{82.05}{\bfseries\dpos{13.65}} & \cellcolor{secondc}\ccx{76.67}{\dpos{6.67}} & \cellcolor{oursc}\ccx{55.44}{\dpos{11.61}} & \cellcolor{secondc}\ccx{78.33}{\dpos{17.00}} & \cellcolor{bestc}\ccx{80.00}{\bfseries\dpos{6.67}} & \cellcolor{bestc}\ccx{58.49}{\bfseries\dpos{13.21}} \\
\rowcolor{oursc} Fix / break & {\scriptsize 15.1/1.6} & {\scriptsize 10.0/3.3} & {\scriptsize 12.6/1.4} & {\scriptsize 17.8/1.1} & {\scriptsize 6.7/0.0} & {\scriptsize 15.1/1.9} \\
\bottomrule
\ccend
\end{panefloat}

\Needspace{10\baselineskip}
\subsection{Framework Analysis}
\label{sec:mechanism}

\begin{wfloat}{figure}[!ht]{0.5}
\centering\colgraphic{0.6}{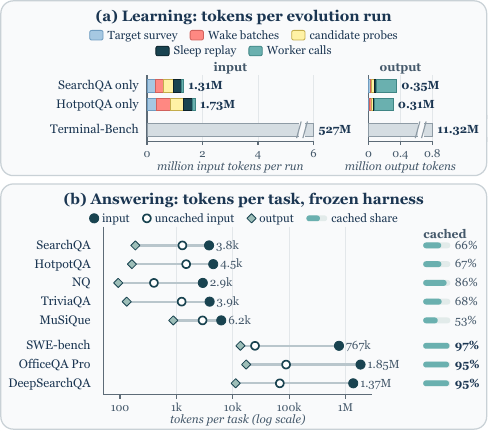}
\caption{Token use during evolution and frozen evaluation. (a) Tokens per
evolution run by phase, with input and output on separate scales. The Terminal-Bench run
logs only its total, which includes source testing; its bars are therefore cut at the
axis and labeled. (b) Mean tokens per evaluated task on a log scale. Uncached input
is part of total input, and the right margin gives the cached share.}
\label{fig:token-profile}
\end{wfloat}

\paragraph{Cost Analysis.}
\label{sec:cost}
On \sq{}, evolution costs 1.31M input and 0.35M output tokens per run, about a
quarter of the input of one pass over the test set. Long-horizon tasks cost far
more (767k input tokens per frozen SWE-bench instance), but caching covers
95--97\% of frozen input on SWE-bench, OfficeQA Pro and DeepSearchQA and
53--86\% on QA (Figure~\ref{fig:token-profile},
Tables~\ref{tab:qa_evolution_tokens} and~\ref{tab:qa_inference_tokens}; Appendix~\ref{sec:qa_tokens}).
\suppressfloats[t]\pfplace{tbp}\begin{panefloat}{figure}
\makeatletter
\begin{minipage}[t]{0.41\textwidth}
\RenewDocumentEnvironment{panefloat}{m O{}}{\captionsetup{type=#1}\def\pf@tabsep{4pt}}{}
\renewcommand{\arraystretch}{1.5}\begin{panefloat}{table}[!ht]
\centering\footnotesize
\caption{Token budgets of single-source QA runs, in millions of tokens per run,
counting input and output tokens of the target and worker. Candidate probes
include all evaluated variants, including rejected ones, and boundary replay
reruns tasks with the target.}
\label{tab:qa_evolution_tokens}
\begin{coltab}{@{\extracolsep{\fill}}lrr@{}}
\toprule
\headrow Phase & \sq{} & \hp{} \\
\midrule
\grouprow{3}{Evolution} \\
Target survey & 0.33 & 0.36 \\
Target training batches & 0.29 & 0.51 \\
Target candidate probes & 0.38 & 0.50 \\
Target boundary replay & 0.32 & 0.33 \\
Worker proposals and reflection & 0.33 & 0.34 \\
\cmidrule(l){1-3}
Target subtotal & 1.32 & 1.70 \\
\textbf{Total evolution} & \textbf{1.66} & \textbf{2.03} \\
\grouprow{3}{Frozen evaluation} \\
Final source test & 2.39 & 0.93 \\
Final transfer test & 2.11 & 2.14 \\
\bottomrule
\end{coltab}
\end{panefloat}

\end{minipage}\hfill
\begin{minipage}[t]{0.555\textwidth}
\RenewDocumentEnvironment{wfloat}{m O{} m}{\captionsetup{type=#1}\pf@wraptrue}{}
\begin{wfloat}{figure}[!ht]{0.5}
\centering\colgraphic{0.5}{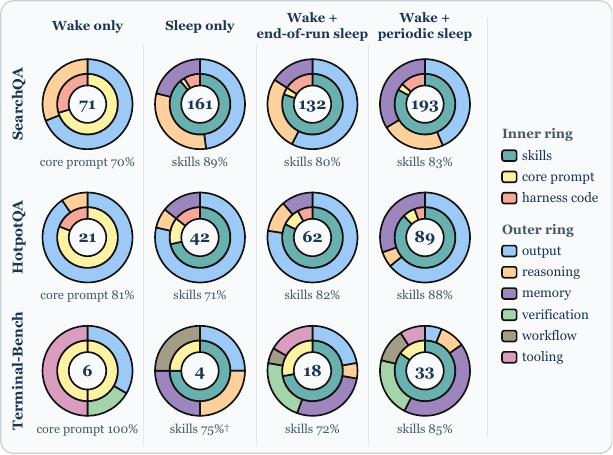}
\caption{Adopted file changes under the four wake and sleep settings of
Table~\ref{tab:timing-combined}. Inner ring: changed
component; outer ring: primary purpose; center: number of changed files,
counting repeat edits to a file and excluding initialization. The label under
each ring gives the largest component's share. $^\dagger$For Terminal-Bench with the sleep stage only, the edit log covers
one run.}
\label{fig:matched-edit-composition}
\end{wfloat}

\end{minipage}
\makeatother
\end{panefloat}

\paragraph{Evolution Analysis.}
Without the sleep stage, the wake stage writes mainly to the core
prompt: 70\% of changed files on \sq{}, 81\% on \hp{} and all six on
Terminal-Bench (Figure~\ref{fig:matched-edit-composition}). With any
sleep schedule, scoped skills hold 71--89\%. The wake stage makes 107 of the 143
changes to answer output, and the sleep stage 92 of the 106 memory changes and 91
of the 95 file removals. Appendix~\ref{sec:case} traces one Terminal-Bench run
(Figure~\ref{fig:case}) where the sleep stage reduces three wake skills to one scoped core
rule.

\wrapclear
\section{Discussion and Limitations}
\paragraph{Evaluating Beyond Endpoint Means.}
A single change can turn correct responses into incorrect ones while the
benchmark mean still rises, because its positive flips outnumber its negative
flips (Eq.~\eqref{eq:acc-flips}; Figure~\ref{fig:breaking}b). Reporting negative
flip rates and frozen transfer alongside final accuracy separates
edits that fix tasks from edits that trade one set of correct answers for
another. Forgetting is also part of learning: a memory that only accumulates lengthens its prompt and increases its cost and the chance that two skills claim the same input,
which the removals of the sleep stage counter (Section~\ref{sec:mechanism}).
Because \cls{} changes only the harness, it runs on closed-weight models; a
third, slower loop could compile core rules that stay stable into weights
\citep{opdevolver2026,su2026coevorsi}.

\paragraph{Limitations.}
\cls{} requires verifiable outcomes, such as exact match or unit tests, to count
paired flips; graded judges would raise the re-evaluation disagreement $\rho$
and widen the sleep-stage margin. Its gains depend on the worker: in the worker
study, Terminal-Bench gains range from 6.67 to 16.67 points. On small benchmarks, the few held-out tasks make the sleep gate conservative and keep skills scoped. We study one target model; other targets may need their
own noise calibration. The published
baselines are compared through their reported scores, and we do not decompose
gains into overfitting and extra test-time compute as \citet{ding2026hda} do for published optimizers.

\section{Conclusion}
Edits learned from a few failures can break answers that were already correct
while the mean still rises. \cls{} separates two update speeds: a fast wake
stage admits scoped edits only if they fix more than they break on paired
probes, and a slow sleep stage consolidates a skill into the always-on core only
when held-out tasks lose no more than re-evaluation noise.

Within its source domain, each harness evolves on a single benchmark and
improves it without trading correct answers for new ones. On QA it fixes
9.6--17.5\% of questions while breaking 0.3--5.0\%, within re-evaluation noise
everywhere except \hp{}; on Terminal-Bench 2.0 it raises the pass rate from
66.67\% to 83.33\%, and its source-task average leads the strongest baseline by
4.63 points. Across domains, the frozen harnesses generalize rather than
overfit: they lead near-domain transfer by 3.83 points and out-of-domain
transfer by 14.71, and \cls{} is the only method above its initial harness on
all nine benchmarks, including DeepSearchQA, where 10 of the 12 published
optimizers fall below their initial harness. Judging and gating each edit by
what it breaks and where it applies, rather than by the mean alone, is what lets
self-improvement grow without breaking.

\FloatBarrier
\bibliographystyle{preprint}
\bibliography{references}
\clearpage
\appendix
\renewcommand{\topfraction}{0.92}\renewcommand{\dbltopfraction}{0.92}
\renewcommand{\textfraction}{0.06}\renewcommand{\floatpagefraction}{0.85}
\renewcommand{\dblfloatpagefraction}{0.85}\setcounter{topnumber}{3}
\setcounter{dbltopnumber}{3}\setcounter{totalnumber}{5}
\makeatletter\setlength{\@fptop}{0pt}\setlength{\@fpsep}{14pt}\makeatother

\section{Implementation Details and Metrics}
\label{sec:impl-details}
Algorithm~\ref{alg:cls} summarizes both stages of \cls{}, Table~\ref{tab:hparams}
lists its hyperparameters, and Table~\ref{tab:impl} lists the
benchmark-specific batch sizes and metrics.

\begin{algorithm}[!ht]
\caption{\cls{} on one source benchmark.}
\label{alg:cls}
\begin{algorithmic}[1]
\REQUIRE harness $H$, batches $B_1,\ldots,B_S$, development tasks $D^{\mathrm{dev}}$, period $k$
\FOR{$t=1,\ldots,S$}
\STATE Run $H$ on $B_t$; keep its failures $B_t^{-}$ and sample successes $B_t^{+}$
\STATE \textit{Wake:} the worker proposes skills, rules or code, giving $H'$
\STATE Score $H'$ on probes $P=B_t^{-}\cup B_t^{+}$; credited net gain $g$
\IF{$g\ge g_{\min}$ and any code edit gains at least 8 points (Section~\ref{sec:wake})}
\STATE $H\gets H'$
\ENDIF
\IF{$t$ is a multiple of $k$ or $t=S$}
\STATE \textit{Sleep:} for up to four new skills $p$, replay $R_p$ without $p$; drop $p$ unless removal loses at least one task net or the worker keeps or merges $p$
\STATE The worker merges, prunes and distills the window, giving $H'$
\STATE Score $H'$ on $D^{\mathrm{dev}}$ and window tasks
\IF{Eq.~\eqref{eq:sleep-gate} holds}
\STATE $H\gets H'$
\ENDIF
\ENDIF
\ENDFOR
\STATE Audit, narrow and consolidate skills into the core; keep the new core
if it passes the consolidation gate (Section~\ref{sec:sleep})
\STATE \textbf{return} $H_S\gets H$
\end{algorithmic}
\end{algorithm}

\begin{wfloat}{table}[!ht]{0.52}
\centering\footnotesize\setlength{\tabcolsep}{3pt}
\caption{Hyperparameters of \cls{}, shared by all benchmarks. Probe gains are in
percentage points (pp) of probe success; other gains count tasks net. A code
edit is compared with the text-only candidate, or with the incumbent when it
changes only code.}
\label{tab:hparams}
\begin{coltab}{@{\extracolsep{\fill}}llr@{}}
\toprule
\headrow Step & Hyperparameter & Value \\
\midrule
\grouprow{3}{Wake stage (Section~\ref{sec:wake})} \\
Admission & Credited net gain $g_{\min}$ & 1 \\
Code edits & Probe gain over comparison & 8 pp \\
\grouprow{3}{Sleep stage (Section~\ref{sec:sleep})} \\
Schedule & Period $k$ (wake batches) & 3 \\
Replication & Skills re-tested per window & $\le4$ \\
 & Attempts replayed per skill, $|R_p|$ & $\le8$ \\
 & Net loss on removal to keep $p$ & $\ge1$ \\
Gate & Noise multiplier $z$ & 1 \\
 & Disagreement rate $\rho$ & 0.09 \\
 & $g_s$ when adding a skill or code & 1 \\
 & Code gain beyond text edits & $\ge1$ \\
 & Code additions per sleep stage & $\le1$ \\
Consolidation & Solved tasks that loaded the skill & $\ge3$ \\
 & Times helped minus times harmed & $\ge0$ \\
\bottomrule
\end{coltab}
\end{wfloat}

\paragraph{Hyperparameters.}
Apart from the batch size in Table~\ref{tab:impl}, every
hyperparameter in Table~\ref{tab:hparams} takes the same value on every
benchmark (Section~\ref{sec:exp-setup}). The disagreement rate $\rho=0.09$ is
measured by re-running an unchanged harness in a calibration run. The \sq{}
target output limit is 16,384 tokens, as in FlashRSI's configurations.

\paragraph{Metrics.}
Scores use a 0--100 scale and each benchmark's native metric: exact match on
QA, the native verifier's pass rate on Terminal-Bench and SWE-bench Verified,
and the official score on OfficeQA Pro and DeepSearchQA. Positive and
negative flips (Eq.~\eqref{eq:flips}) compare two harnesses on identical task
IDs, and the negative flip rate (NFR) divides negative flips by the number of
compared tasks (Section~\ref{sec:retention}). Token counts include cached input and reasoning
output.
\wrapclear\begin{panefloat}{table}[!ht]
\centering\footnotesize
\caption{Benchmark-specific settings. $B$ is the wake-stage batch size. Transfer benchmarks reuse the frozen source harness and are never
evolved themselves.}
\label{tab:impl}
\begin{coltab}{@{\extracolsep{\fill}}lrl@{}}
\toprule
\headrow Benchmark & $B$ & Metric \\
\midrule
\grouprow{3}{Source tasks} \\
\sq{}, \hp{} & 4 & Exact match \\
Terminal-Bench 2.0 & 8 & Pass rate \\
\grouprow{3}{Near-domain transfer} \\
NQ, TriviaQA, MuSiQue & -- & Exact match \\
SWE-bench Verified & -- & Pass rate \\
\grouprow{3}{Out-of-domain transfer} \\
OfficeQA Pro & -- & Official score \\
\bottomrule
\end{coltab}
\end{panefloat}

\paragraph{Terminal-Bench Split.}
We use the FlashRSI split of Terminal-Bench 2.0,
with 44 training, 15 development and 30 test tasks.
At the default batch size of $B=8$, one full pass
over the training split comprises 6 wake batches.

\section{Localized Regressions of Released Harnesses}
\label{sec:development}
Table~\ref{tab:slices} compares the twelve released harnesses per source with
their own starting harnesses on matched HotpotQA questions, split by answer
type and evidence.
\begin{panefloat}{table}[!ht]
\centering
\small
\caption{Localized regressions of released harnesses on matched HotpotQA
slices, in percentage points against each harness's own starting harness.
Evidence presence uses normalized matching; yes/no examples are excluded
there.}
\label{tab:slices}
\begin{coltab}{@{\extracolsep{\fill}}lrr@{}}
\toprule
\headrow HotpotQA slice & Pairs & $\Delta$ EM \\
\midrule
\grouprow{3}{SearchQA-evolved harnesses} \\
Dev, all & 1,800 & $+2.6$ \\
Dev, yes/no & 96 & $-3.1$ \\
Shifted, all & 1,800 & $-0.4$ \\
Shifted, yes/no & 132 & $-9.1$ \\
\addlinespace
\grouprow{3}{HotpotQA-evolved harnesses} \\
Shifted, evidence contains answer & 996 & $+0.2$ \\
Shifted, evidence lacks answer & 672 & $-4.3$ \\
\bottomrule
\end{coltab}
\end{panefloat}

\section{Token Breakdown}
\label{sec:qa_tokens}
Figure~\ref{fig:token-profile} breaks down token use during evolution and
frozen evaluation. The Terminal-Bench run, which includes source
testing, uses 527M input tokens.
Table~\ref{tab:qa_evolution_tokens} counts all
calls during evolution. Candidate probes include rejected updates and
text-only probes for joint prompt and code proposals. The final source and
transfer tests use the frozen final snapshot. In
Table~\ref{tab:qa_inference_tokens}, the single-source row routes each benchmark
to its source harness. Covering all five columns, its evolution
budget includes both single-source runs.
\pfplace{!h}
\begin{panefloat}{table*}[t]
\centering
\footnotesize\setlength{\tabcolsep}{2.8pt}
\caption{Frozen QA inference in thousands of tokens per task, including all recorded target-model calls per task. Uncached and cached are the two parts of input. Reason.\ is the reasoning subset of output. Total sums input and output. The macro average weights the five benchmarks equally. The baseline mean covers all twelve methods.}
\label{tab:qa_inference_tokens}
\resizebox{\textwidth}{!}{\begin{tabular*}{\widetab}{@{\extracolsep{\fill}}lrrrrrrrrrr@{}}
\toprule
\headrow & \multicolumn{5}{c}{Per-benchmark totals} & \multicolumn{5}{c}{Five-benchmark macro average} \\
\cmidrule(lr){2-6}\cmidrule(lr){7-11}
\headrow Harness & \sq{} & \hp{} & NQ & TriviaQA & MuSiQue & Uncached & Cached & Output & Reason. & Total \\
\midrule
Built-in initial & 2.10 & 2.36 & 1.19 & 2.01 & 4.43 & 1.24 & 0.99 & 0.20 & 0.19 & 2.42 \\
Released initial snapshot & 2.01 & 2.29 & 1.16 & 2.00 & 4.39 & 1.22 & 0.95 & 0.19 & 0.18 & 2.37 \\
ACE & 9.47 & 9.47 & 8.60 & 9.95 & 12.04 & 1.27 & 8.37 & 0.27 & 0.26 & 9.91 \\
SkillOpt & 5.93 & 4.84 & 5.06 & 6.03 & 7.29 & 1.26 & 4.25 & 0.32 & 0.32 & 5.83 \\
DarwinX & 2.39 & 2.59 & 1.55 & 2.39 & 4.64 & 1.26 & 1.24 & 0.21 & 0.20 & 2.71 \\
Mean of 12 released baselines & 3.64 & 4.02 & 2.76 & 3.65 & 6.25 & 1.51 & 2.28 & 0.28 & 0.27 & 4.07 \\
\cls{}, single-source & 3.98 & 4.66 & 3.03 & 4.01 & 7.12 & 1.46 & 2.81 & 0.29 & 0.28 & 4.56 \\
\bottomrule
\end{tabular*}}
\end{panefloat}

\begin{panefloat}{figure}[!ht]
\centering
\colgraphic{0.7}{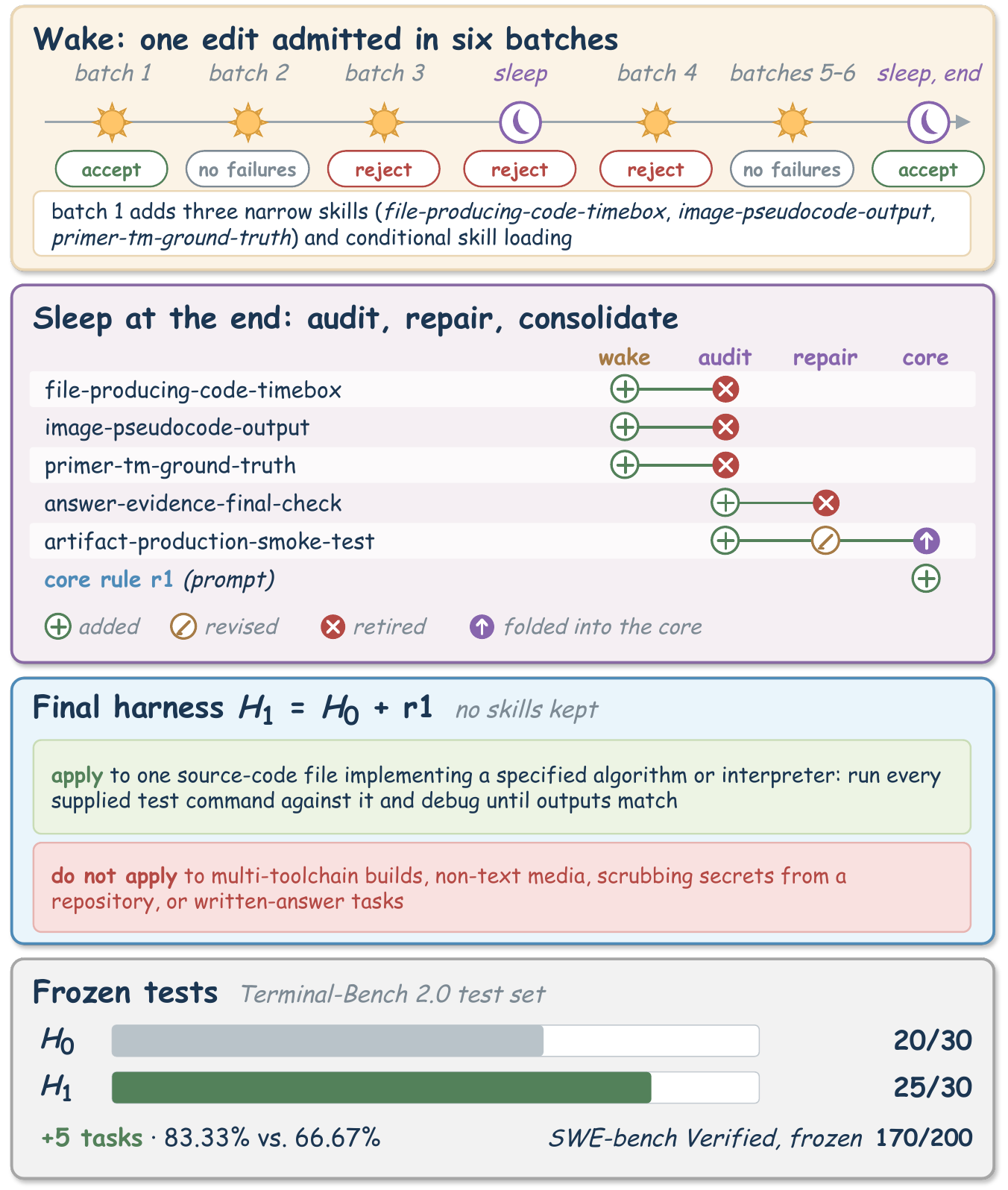}
\caption{Evolution of one Terminal-Bench harness under \cls{}. The wake stage
admits a single edit, three narrow skills, over six batches. The sleep stage at
the end of the run retires them, revises the skills its own audit added, and
folds one into a core rule r1 that states where it applies and where it does
not. The final harness solves 25 of the 30 Terminal-Bench test tasks, against 20
for the initial harness.}
\label{fig:case}
\end{panefloat}

\section{Additional Analyses}
\label{sec:additional}
\subsection{Terminal-Bench Case Study}
\label{sec:case}
Figure~\ref{fig:case} follows one Terminal-Bench run from the initial harness
$H_0$ to the final harness $H_1$. The run uses the default configuration: batch
size $B=8$ over the 44 training tasks, that is, six wake batches, a periodic sleep
stage every $k=3$ batches, and the target and worker models of
Section~\ref{sec:exp-setup}. The wake stage admits an edit only once, after
the first batch: three narrow skills, such as a time box for code that must
produce a file, together with conditional skill loading in the prompt. The
second, fifth and sixth batches produce no failures, and the edits proposed after the third and
fourth batches, as well as the periodic sleep stage after the third, fail their
gates. The sleep stage at the end of the run then audits the harness. The
audit retires all three wake skills and adds two verification skills; repair drops one of them and revises the other, and consolidation
folds the remaining skill into a single core rule. The rule is scoped: it
applies when one source file must implement a specified algorithm or
interpreter and pass supplied tests, and it excludes multi-toolchain builds,
non-text media, secret scrubbing and written answers. $H_1$ keeps no skills,
solves 25 of the 30 Terminal-Bench test tasks against 20 for $H_0$, and passes
170 of 200 SWE-bench Verified tasks when frozen (Table~\ref{tab:miniagent-overview}).
Wake-stage edits thus reach the always-on core only after the sleep stage has reduced
them to one rule with an explicit scope.

\subsection{Paired Coding Cases}
\label{sec:coding_cases}
We pair the initial harness with the three final Terminal-Bench harnesses, one
per seed, on identical test tasks, which, like SWE-bench Verified, take no part
in evolution. We list only tasks whose outcome changes in the same direction
under all three harnesses, so run-to-run variation cannot explain them.

\paragraph{No Edit Names a Test Task.}
The three harnesses share no edit. One keeps the core rule r1 of
Figure~\ref{fig:case}, one a core rule for removing secrets from a repository
and two skills, for building from a vendored source archive and for locating an
event in a video, and one a single skill that checks a produced file against
the task's own run command. Each skill records the training tasks it came from,
such as \textit{sqlite-with-gcov} and \textit{video-processing}. No harness
changes code or mentions a test task, its files or its expected output; the
edits state procedures, such as running the task's own check before answering.

\paragraph{Terminal-Bench.}
Three test tasks fail under the initial harness and pass under all three final
harnesses. \textit{make-mips-interpreter} asks for a MIPS interpreter,
\texttt{vm.js}, that boots a supplied Doom binary and saves the first rendered
frame. \textit{db-wal-recovery} asks to repair a corrupted SQLite write-ahead
log and export all 11 records to JSON. \textit{bn-fit-modify} asks to recover
the graph of a Bayesian network from 10k samples, intervene on one variable and
sample from the intervened network. One task breaks under all three:
\textit{extract-moves-from-video} asks to transcribe every move
typed in a recorded Zork session into a text file. The initial harness finishes
it in 41 minutes, while the final harnesses exhaust the 100-turn limit or the
one-hour timeout.

\paragraph{SWE-bench Verified.}
On the 48 SWE-bench Verified tasks that were also run with the initial harness,
the frozen Terminal-Bench harnesses solve 36--39 against 34. Two tasks are fixed
by all three harnesses, and no task is broken by all three. In
\textit{django-16454}, subparsers of a Django management command lose the
parser's error formatting, so a missing argument raises a traceback instead of
a usage message. In \textit{matplotlib-24870},
\texttt{contour} should detect a Boolean array and draw a single level at 0.5. Since SWE-bench Verified never enters evolution, these
fixes reflect transfer, not fitting.

\end{document}